\documentclass[11pt]{article}
\usepackage[preprint]{acl}
\usepackage{times,latexsym}

\usepackage[T1]{fontenc}
\usepackage[utf8]{inputenc}
\usepackage{graphicx,booktabs,colortbl,amsmath,amssymb,placeins}
\definecolor{vsLight}{HTML}{E7EEF6}
\definecolor{vsMint}{HTML}{E8F4EE}
\definecolor{vsBlue}{RGB}{40,89,145}
\definecolor{vsTeal}{RGB}{24,119,111}
\usepackage{algorithmic}
\usepackage{dblfloatfix}

\title{VideoScale: Uncovering Decisive Moments by Tracking\\Evidence Balance in Long Video Understanding}
\author{Yuhao Qin, Junbo Wang, Yuke Li, Yining Zhu\\
  \normalfont Northwestern Polytechnical University, Xi'an, China\\
  \normalsize\texttt{qinyuhaoswu@163.com, jbwang@nwpu.edu.cn}\\
  \normalsize\texttt{liyuke@nwpu.edu.cn, yiningzhu@nwpu.edu.cn}}
\hypersetup{
  pdftitle={VideoScale: Uncovering Decisive Moments by Tracking Evidence Balance in Long Video Understanding},
  pdfauthor={Yuhao Qin, Junbo Wang, Yuke Li, Yining Zhu}
}
\begin{document}
\maketitle
\begin{abstract}
Long video understanding requires multimodal large language models (MLLMs) to locate brief visual cues among thousands of frames. Frame selection and iterative video search focus a limited visual budget on relevant events, yet the views that best match a question may reveal only what competing answers have in common. We address this \emph{relevance--discriminability gap} with VideoScale, a training-free framework that tracks shifts in the balance of evidence among candidate answers. Our central insight is that a brief cue can distinguish groups of plausible answers even when it leaves the leading prediction unchanged. Specifically, (i) a visual transition index links previews to source intervals, (ii) evidence balance tracking identifies the strongest contrast between answer groups at each moment relative to the average support across previews, and (iii) chronological source replay combines detailed views of the selected moments with a global overview for joint reasoning. VideoScale consistently improves on uniform sampling across four benchmarks and three frozen MLLMs. With Qwen2.5-VL-7B, it outperforms VLM relevance ranking by 3.0 to 3.7 percentage points on Video-MME, LongVideoBench and MLVU.
\end{abstract}

\section{Introduction}
Recent advances in multimodal large language models (MLLMs) have substantially improved video understanding \citep{li2024llava,zhang2024llava,bai2025qwen25vltechnicalreport}. As context windows grow, these models can follow events over increasingly long sequences \citep{zhang2024long,shu2025video}. Yet a brief interaction can still determine the answer to a question about hours of footage. With a fixed visual token budget, broader temporal coverage leaves fewer tokens for the details of each scene.

\begin{figure}[t]
\centering
\includegraphics[width=\columnwidth]{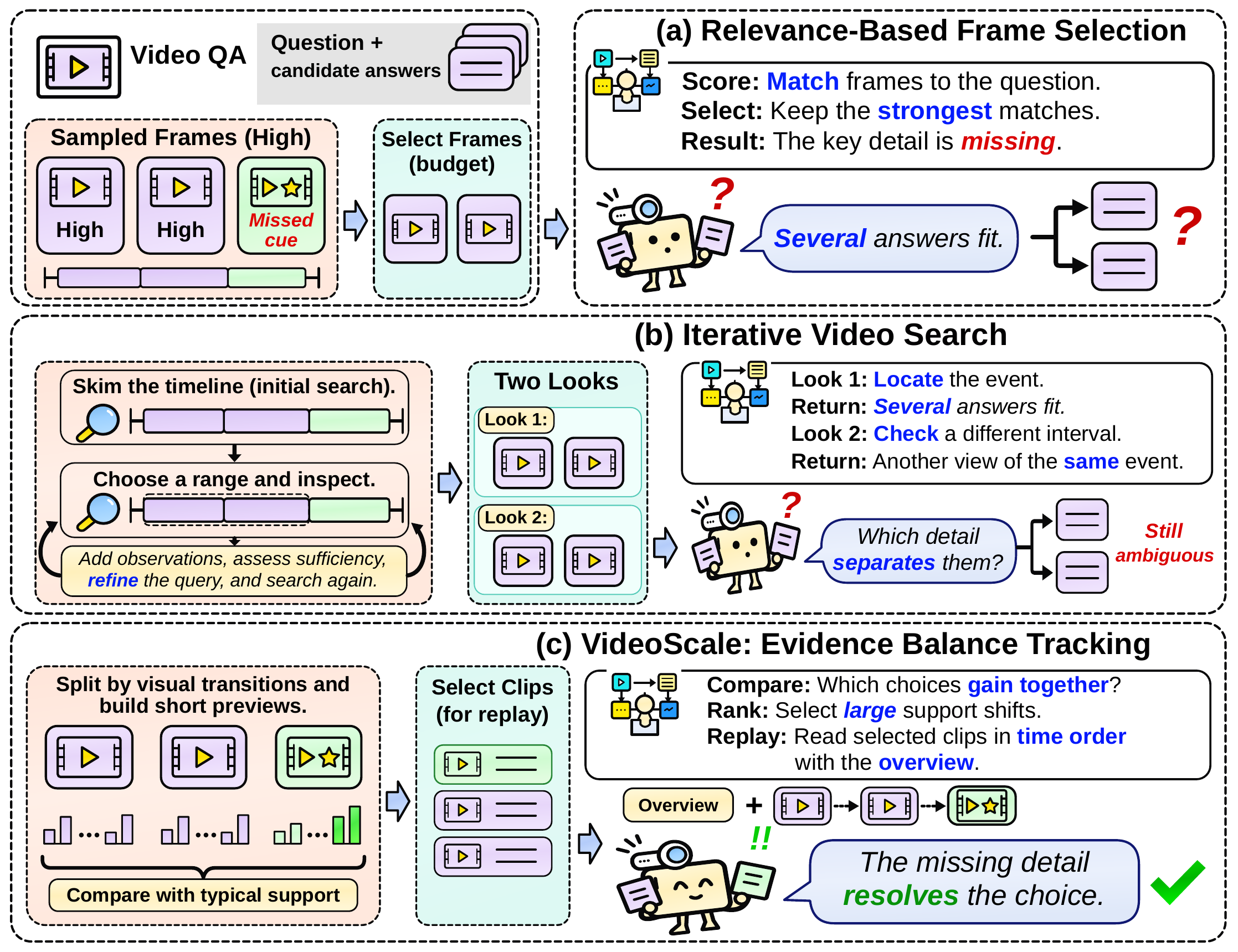}
\caption{\textbf{The relevance--discriminability gap.} (a) Relevance-based frame selection and (b) iterative video search can both miss the cue (star) that distinguishes plausible answers. (c) VideoScale tracks shifts in the balance of evidence to locate such cues.}
\label{fig:videoscale-motivation}
\end{figure}

Frame selection directs this budget toward relevant views \citep{tang2025adaptive,yao2025gens}. Retrieval systems augment the visual context with aligned text or observations from memory \citep{luo2026video,chen2026memdreamer}. Iterative video search lets agents follow clues across scenes \citep{yang2026videodetective,zeng2026videoo3} and check whether the evidence suffices to answer the question \citep{pan2026timesearch,liu2026trace}.

The very cues that help locate an event can be common to all plausible answers. Consider a person reaching across a table. A clear view of the person and the object on the table makes the scene easy to retrieve. Whether the person points to the object, slides it aside or picks it up may hinge on a fleeting change in the position of the object relative to the hand.

We call this mismatch the \emph{relevance--discriminability gap}. Figure~\ref{fig:videoscale-motivation} illustrates how the distinguishing detail can fall outside the strongest matches to the question (a). Even another view of the right event can leave the same answers plausible (b). VideoScale uses evidence balance tracking to locate the moment when support shifts among those answers (c).

Our approach is inspired by how people resolve ambiguity when reviewing a long video. A viewer can hold several interpretations in mind and return to the point where their relative plausibility changes. In the example above, the first movement of the object makes pointing less likely. This glimpse tells the viewer where to look again, even before it becomes clear whether the object slides or leaves the table.

This observation motivates \textbf{VideoScale}, a training-free framework for discovering decisive moments in long videos. Each choice's average support across previews provides a reference. A preference that persists across many scenes tells us little about where to look. Evidence balance tracking identifies moments when several choices gain support together, even if the leading answer stays the same.

We formulate evidence selection as a search for the strongest contrast between complementary groups of answers at each moment. The visual evidence determines which choices belong together, so the grouping can vary from one scene to the next. The maximum weighted contrast admits a closed-form solution that can be computed in $O(C)$ time per preview, where $C$ is the number of choices. The model then revisits the selected moments in chronological order to resolve the question in context.

VideoScale improves on uniform sampling across four benchmarks and three frozen backbones. With Qwen2.5-VL-7B, accuracy on Video-MME Long rises from 49.6\% to 60.0\%. On LongVideoBench, replacing VLM relevance ranking with the evidence balance score raises timestamp Hit@3 from 63.5\% to 70.1\% and answer accuracy from 60.8\% to 63.9\% under the same replay budget.

\section{Related Work}
\label{sec:related-work}
\paragraph{Long video representations.}
LongVA and Video-XL extend the visual context of video models \citep{zhang2024long,shu2025video}. DrVideo and AdaVideoRAG organize video content for retrieval \citep{ma2025drvideo,xue2025adavideorag}. Video-RAG augments frames with aligned text \citep{luo2026video}, while MemDreamer links observations in a hierarchical graph \citep{chen2026memdreamer}. VideoScale indexes compact previews and retains access to the corresponding source intervals.

\paragraph{Frame selection.}
AKS balances relevance and coverage \citep{tang2025adaptive}. Other methods verify visual relations \citep{guo2025logicframes} or encode temporal context \citep{hu2026framescout}. WFS-SB detects semantic boundaries from changes in query relevance \citep{chen2026wfssb}. Within an event, relevance can remain high even as the evidence shifts between answers. QAV scores a frame by its best match across question--answer pairs \citep{islam2026qav}. The maximum alone cannot tell whether several answers match equally well. VideoScale tracks how each choice's support departs from its mean across previews, revealing distinctions even when the leading answer stays the same.

\paragraph{Video agents.}
Agents use earlier observations to guide subsequent search \citep{wang2024videoagent,wang2025videotree,xie2025video,yang2026longvt}. VideoSEAL delegates answering to a visual inspector \citep{qiu2026videoseal}. Reflect-R1 retrieves evidence to check an initial answer \citep{chen2026reflect}, while TRACE tests answer stability as evidence accumulates \citep{liu2026trace}. VideoScale scores previews independently of earlier predictions. Shifts from each choice's temporal mean determine which intervals the model reads in one joint pass.

\section{Method}
\label{sec:method}
\subsection{Overview}
\begin{figure*}[t]
\centering
\includegraphics[width=\textwidth]{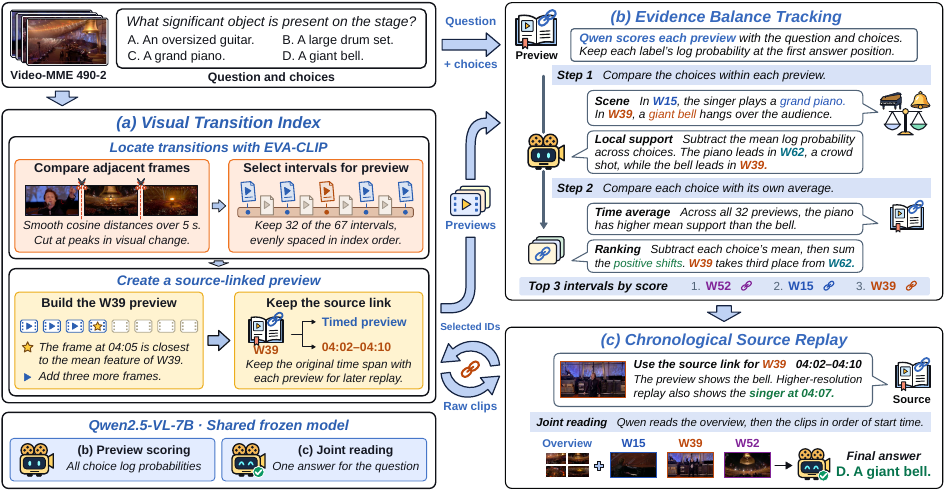}
\caption{\textbf{Overview of VideoScale.} (a) The visual transition index links compact previews to their source intervals. (b) Evidence balance tracking compares support for each choice across previews to identify moments that best distinguish competing answers. (c) Chronological source replay combines detailed views of these moments with a global overview for joint reasoning.}
\label{fig:videoscale-framework}
\end{figure*}

VideoScale selects moments according to the distinctions they reveal among candidate answers. A cue can guide selection even when it leaves several answers plausible. We exploit this property to direct detailed inspection under a limited visual budget (Figure~\ref{fig:videoscale-framework}).

Given a video $V$, a question $q_{\mathrm{text}}$ and choices $\mathcal A=\{a_1,\ldots,a_C\}$, a frozen MLLM $F$ surveys up to $B$ previews from the \emph{visual transition index}. \emph{Evidence balance tracking} identifies the strongest contrast between groups of answers in each preview. Through \emph{chronological source replay}, $F$ interprets up to $K$ selected intervals jointly with a global overview.

\subsection{Visual Transition Index}
\label{sec:transition-index}
The temporal unit of comparison determines which visual cues the model evaluates together. A fixed window can straddle a change of scene, blending evidence from distinct views. We use visual transitions to define intervals that follow changes in the video content.

For consecutive normalized frame features $x_i$ and $x_{i+1}$, the transition strength is
\begin{equation}
d_i=1-x_i^{\mathsf T}x_{i+1}.
\label{eq:transition-score}
\end{equation}
Peaks in the smoothed sequence \citep{virtanen2020scipy} partition the video into $N$ contiguous intervals. We retain $T=\min(B,N)$ entries evenly spaced in interval order and denote their indices by $\mathcal W$.

Each entry $(u_w,\tau_w,\pi_w)$ links a compact preview $u_w$ to its time span $\tau_w$ and source location $\pi_w$. The preview supports comparison across the timeline, while the link preserves access to details absent from the preview. All questions about a video share the index. Each question induces its own ranking.

\subsection{Evidence Balance Tracking}
\label{sec:evidence-balance}
\paragraph{Evidence across competing answers.}
A local prediction identifies the most likely answer in a given view. To determine what the view contributes, we also need to know which alternatives gain or lose support. We therefore represent each preview by a distribution over the full set of choices.

Each choice has a fixed single-token label across previews. Given the question, choices and timestamped preview $u_w$, $F$ produces the logits for all $C$ labels at the first answer position in one forward pass. A softmax over these labels alone gives the \emph{support profile} $(p_{w,c})_{c=1}^{C}$. With $z_{w,c}=\log p_{w,c}$, the local support for $c$ is its mean log odds against the choices in that preview \citep{aitchison1986compositional},
\begin{equation}
  q_{w,c}
  =
  z_{w,c}
  -
  \frac{1}{C}\sum_{j=1}^{C}z_{w,j}.
  \label{eq:relative-support}
  \end{equation}

\paragraph{Temporal centering across previews.}
An answer may receive strong support in a preview simply because the model favors it throughout the video. We use each choice's mean local support $\mu_c$ over the $T$ equally weighted previews as its temporal reference. The shift at $w$ is
\begin{equation}
 r_{w,c}=q_{w,c}-\mu_c,\quad
 \mu_c=\frac1T\sum_{v\in\mathcal W}q_{v,c}.
 \label{eq:moment-specific-shift}
\end{equation}
For any two choices $i$ and $j$, temporal centering measures the departure of their local log odds from their mean across previews,
\begin{equation}
  \begin{aligned}
  r_{w,i}-r_{w,j}={}&\log\frac{p_{w,i}}{p_{w,j}}\\
  &-\frac{1}{T}\sum_{v\in\mathcal W}\log\frac{p_{v,i}}{p_{v,j}}.
  \end{aligned}
  \label{eq:odds}
  \end{equation}
Any fixed preference in log odds cancels in this comparison. An interval that weakens one interpretation relative to another can therefore stand out even if the leading answer remains unchanged.

\paragraph{Contrast between answer groups.}
Pairwise comparisons alone leave open which answers to compare. A cue that favors two choices equally over the rest preserves their mutual odds while separating them from the other choices. We allow the evidence in each preview to determine the partition that best captures this distinction.

For any nonempty proper subset $S$ of the choices, let $\bar S$ denote its complement and $\bar r_{w,S}$ the mean shift in $S$. Since the shifts sum to zero, the gain on one side equals the loss on the other. We define the \emph{evidence balance score} by the strongest contrast that the moment reveals,
\begin{align}
  m_w&=\max_{S}\left|\sum_{c\in S}r_{w,c}\right|\nonumber\\
     &=\max_S\frac{|S|\,|\bar S|}{C}
       \left|\bar r_{w,S}-\bar r_{w,\bar S}\right|.
  \label{eq:contrast}
  \end{align}
The difference in group means measures the separation between the two groups. The weight accounts for the number of choices on each side, so the score captures both evidence for a single answer and evidence shared by several alternatives.

\paragraph{Optimal group contrast.}
Although the number of possible partitions grows exponentially, the direction of the shifts determines a maximizing group. For any nonzero shift vector, the set of choices with positive shifts captures the entire gain in support. No subset can gain more, and the complement loses exactly as much. Hence
\begin{equation}
  m_w
  =
  \frac{1}{2}\left\|r_{w,:}\right\|_1
  =
  \sum_{c=1}^{C}\max(r_{w,c},0).
  \label{eq:shift-score}
  \end{equation}
We recover both the partition and its contrast in $O(C)$ time per preview. For $C\leq 3$, the group contrast always equals the largest absolute shift, $m_w=\|r_{w,:}\|_\infty$. It exceeds this value exactly when at least two choices gain support and at least two lose it.

The partition identifies which choices gain support together, and the contrast ranks the interval for replay. We select the $k=\min(K,T)$ intervals with the highest evidence balance scores as $\mathcal S_K$, resolving ties in temporal order.

\subsection{Chronological Source Replay}
\label{sec:source-replay}
The magnitude of a shift determines how strongly a moment distinguishes the choices. Equally strong shifts can favor different answers, and a single shift can leave several alternatives unresolved. The ranking guides selection, while the model resolves the question through joint reading.

For each $w\in\mathcal S_K$, the source link $\pi_w$ allows us to resample a detailed view $v_w$ at higher resolution. Let $w_1,\ldots,w_k$ be the selected indices ordered by their starting times. The same frozen model reads the recovered views alongside a global overview $\mathcal V_{\mathrm g}$ sampled uniformly across $V$,
\begin{equation}
\begin{aligned}
\mathcal V_{\mathrm{src}}&=((\tau_{w_i},v_{w_i}))_{i=1}^{k},\\
\hat a&=F(\mathcal V_{\mathrm g},\mathcal V_{\mathrm{src}},q_{\mathrm{text}},\mathcal A).
\end{aligned}
\label{eq:final-inference}
\end{equation}
Chronological order preserves the sequence of events across the selected intervals. The overview provides context beyond them, including recurring cues that carry little weight in selection but may help resolve the question. The reader receives the visual inputs, question and choices without the preview predictions.

\FloatBarrier

\FloatBarrier
\newcommand{\reproduced}{\ensuremath{^{\dagger}}}
\newcommand{\vsResultStyle}{\fontsize{9}{10.5}\selectfont\setlength{\tabcolsep}{2pt}\renewcommand{\arraystretch}{1.04}}
\newcolumntype{Y}[1]{>{\raggedleft\arraybackslash}p{\dimexpr#1\linewidth-2\tabcolsep\relax}}
\newcolumntype{Z}[1]{>{\raggedright\arraybackslash}p{\dimexpr#1\linewidth-2\tabcolsep\relax}}
\newcommand{\LlavaShort}{73.2}
\newcommand{\LlavaMedium}{63.8}
\newcommand{\LlavaLong}{52.9}
\newcommand{\LlavaAll}{63.3}
\newcommand{\LlavaLVB}{58.2}
\newcommand{\LlavaMLVU}{70.8}
\newcommand{\LlavaEgo}{57.6}
\newcommand{\InternShort}{74.8}
\newcommand{\InternMedium}{65.0}
\newcommand{\InternLong}{52.8}
\newcommand{\InternAll}{64.2}
\newcommand{\InternLVB}{60.0}
\newcommand{\InternMLVU}{68.9}
\newcommand{\InternEgo}{59.8}
\newcommand{\BaseShort}{70.0}
\newcommand{\BaseMedium}{60.4}
\newcommand{\BaseLong}{49.6}
\newcommand{\BaseAll}{60.0}
\newcommand{\BaseLVB}{52.5}
\newcommand{\BaseMLVU}{66.1}
\newcommand{\BaseEgo}{59.0}
\newcommand{\UniformSixtyFour}{58.4 & 50.4 & 63.9}
\newcommand{\UniformFiveTwelve}{63.3 & 55.2 & 68.8}
\newcommand{\UniformSevenSixtyEight}{64.9 & 56.1 & 69.7}
\newcommand{\ScaleAll}{67.4}
\newcommand{\ScaleLVB}{63.9}
\newcommand{\ScaleMLVU}{70.6}
\newcommand{\ScaleThree}{\ScaleAll & \ScaleLVB & \ScaleMLVU}
\newcommand{\ScaleLong}{60.0}
\newcommand{\MTRLong}{52.4}
\newcommand{\LongVTLong}{52.0}
\newcommand{\SEALLong}{53.7}
\newcommand{\LongVTAll}{61.3}
\newcommand{\LongVTVal}{55.5}
\newcommand{\LongVTThree}{\LongVTAll & \LongVTVal & 59.8}
\newcommand{\MTRAll}{62.6}
\newcommand{\MTRVal}{56.4}
\newcommand{\MTRThree}{\MTRAll & \MTRVal & 57.6}
\newcommand{\SEALAll}{63.1}
\newcommand{\SEALVal}{62.3}
\newcommand{\SEALThree}{\SEALAll & \SEALVal & 67.9}

\def\MTRMME{104.6}
\def\MTRLVB{127.4}
\def\MTRMLVU{115.5}
\def\LongVTMME{127.3}
\def\LongVTLVB{201.6}
\def\LongVTMLVU{135.8}
\def\SEALMME{113.0}
\def\SEALLVB{125.3}
\def\SEALMLVU{121.5}
\def\FramesMME{242256/2700}
\def\FramesLVB{133738/1337}
\def\FramesMLVU{93.1}

\newcommand{\VSMetric}[1]{\fpeval{round((#1),1)}\ifnum\fpeval{round(10*(#1),0)}=\fpeval{10*round((#1),0)}\relax.0\fi}
\newcommand{\VSBenchmarkMean}[3]{\VSMetric{((#1)+(#2)+(#3))/3}}
\newcommand{\MTRFrames}{\VSBenchmarkMean{\MTRMME}{\MTRLVB}{\MTRMLVU}}
\newcommand{\LongVTFrames}{\VSBenchmarkMean{\LongVTMME}{\LongVTLVB}{\LongVTMLVU}}
\newcommand{\SEALFrames}{\VSBenchmarkMean{\SEALMME}{\SEALLVB}{\SEALMLVU}}
\newcommand{\ScaleFrames}{\VSBenchmarkMean{\FramesMME}{\FramesLVB}{\FramesMLVU}}

\newcommand{\UniformMainRow}{\BaseShort & \BaseMedium & \BaseLong & \BaseAll & \BaseLVB & \BaseMLVU & \BaseEgo}
\section{Experiments}
\definecolor{vsGain}{RGB}{0,115,65}
\newcommand{\vsgain}[2]{\textbf{#1}\,\textcolor{vsGain}{\fontsize{7}{8}\selectfont(+\fpeval{round(#1-#2,1)}\ifnum\fpeval{round((#1-#2)*10,0)}=\fpeval{round(#1-#2,0)*10}\relax.0\fi)}}
\definecolor{VSBlue}{HTML}{3C43A6}
\definecolor{VSTeal}{HTML}{007969}
\newcommand{\vsTableName}{\mbox{\bfseries
  \textcolor{VSBlue}{V}\textcolor{VSBlue!89!VSTeal}{i}%
  \textcolor{VSBlue!78!VSTeal}{d}\textcolor{VSBlue!67!VSTeal}{e}%
  \textcolor{VSBlue!56!VSTeal}{o}\textcolor{VSBlue!44!VSTeal}{S}%
  \textcolor{VSBlue!33!VSTeal}{c}\textcolor{VSBlue!22!VSTeal}{a}%
  \textcolor{VSBlue!11!VSTeal}{l}\textcolor{VSTeal}{e}}}
\newcommand{\vsGroup}[1]{\rowcolor{vsLight}\multicolumn{9}{l}{\strut\textbf{#1}}\\}
\begin{table*}[t]\centering
\begingroup
\fontsize{8}{10.1}\selectfont
\setlength{\tabcolsep}{1.0pt}
\renewcommand{\arraystretch}{1.02}
\begin{tabular*}{\linewidth}{@{\extracolsep{\fill}}llccccccc@{}}
\toprule
\multicolumn{2}{@{}l}{\textbf{Model}} & \multicolumn{4}{c}{\textbf{Video-MME}} & \textbf{LVB} & \textbf{MLVU} & \textbf{EgoSchema}\\
\cmidrule(lr){3-6}\cmidrule(lr){7-7}\cmidrule(lr){8-8}\cmidrule(l){9-9}
&&Short&Medium&Long&All&Val&M-Avg&Val\\
\midrule
\vsGroup{Proprietary Models}
\multicolumn{2}{@{}l}{Gemini-1.5-Pro~\citep{team2024gemini}} & 81.7 & 74.3 & 67.4 & 75.0 & 64.0 & 61.8 & -- \\
\multicolumn{2}{@{}l}{GPT-4o~\citep{hurst2024gpt}} & 80.0 & 70.3 & 65.3 & 71.9 & 66.7 & 64.6 & 70.4 \\
\vsGroup{Open-Source Models}
\multicolumn{2}{@{}l}{Video-R1-7B~\citep{feng2026video}} & 72.2 & 58.1 & 52.3 & 60.8 & 60.1 & 68.5 & -- \\
\multicolumn{2}{@{}l}{VideoLLaMA-2-72B~\citep{cheng2024videollama}} & 69.8 & 59.9 & 57.6 & 62.4 & -- & 61.2 & -- \\
\multicolumn{2}{@{}l}{LLaVA-OneVision-72B~\citep{li2024llava}} & 76.7 & 62.2 & 60.0 & 66.3 & 61.3 & 68.0 & -- \\
\multicolumn{2}{@{}l}{LongVA-7B~\citep{zhang2024long}} & 61.1 & 50.4 & 46.2 & 52.6 & 47.8 & 56.3 & -- \\
\multicolumn{2}{@{}l}{Video-XL-7B~\citep{shu2025video}} & 64.0 & 53.2 & 49.2 & 55.5 & 50.7 & 64.9 & -- \\
\multicolumn{2}{@{}l}{VideoChat2-7B~\citep{li2024mvbench}} & 48.3 & 37.0 & 33.2 & 39.5 & 39.3 & 47.9 & 64.6 \\
\multicolumn{2}{@{}l}{LLaVA-Video-7B\reproduced~\citep{zhang2024llava}} & \LlavaShort & \LlavaMedium & \LlavaLong & \LlavaAll & \LlavaLVB & \LlavaMLVU & \LlavaEgo \\
\multicolumn{2}{@{}l}{InternVL-2.5-8B\reproduced~\citep{chen2024expanding}} & \InternShort & \InternMedium & \InternLong & \InternAll & \InternLVB & \InternMLVU & \InternEgo \\
\multicolumn{2}{@{}l}{Qwen2.5-VL-7B\reproduced~\citep{bai2025qwen25vltechnicalreport}} & \UniformMainRow \\
\vsGroup{Long Video Understanding Methods}
\textbf{Method} & \textbf{Answer model} & Short & Medium & Long & All & Val & M-Avg & Val\\
\midrule
VideoDetective~\citep{yang2026videodetective} & Qwen3-VL-8B & -- & -- & 55.6 & -- & 60.2 & -- & -- \\
Conan~\citep{ouyang2026conan} & Qwen2.5-VL-7B & -- & -- & -- & 60.5 & 56.6 & 63.4 & -- \\
EVA-GRPO~\citep{zhang2026eva} & Qwen2.5-VL-7B & -- & -- & 48.4 & 60.2 & 55.0 & -- & -- \\
VideoZoomer~\citep{ding2026videozoomer} & Qwen2.5-VL-7B & -- & -- & 55.8 & 65.2 & 57.7 & 68.8 & -- \\
FrameThinker~\citep{he2025framethinker} & Qwen2.5-VL-7B & -- & -- & 47.6 & -- & 52.9 & 59.1 & -- \\
VideoMind~\citep{liu2025videomind} & Qwen2-VL-7B & -- & -- & 49.3 & 57.6 & 55.7 & 64.4 & -- \\
GenS~\citep{yao2025gens} & Qwen2.5-VL-7B & -- & -- & 49.7 & 58.1 & 41.6 & 58.0 & -- \\
AdaVideoRAG~\citep{xue2025adavideorag} & Qwen2.5-VL-7B & 72.8 & 59.1 & 47.7 & 59.9 & -- & -- & -- \\
DrVideo~\citep{ma2025drvideo} & GPT-4o & -- & -- & 50.4 & 62.5 & 55.9 & 62.4 & 66.4 \\
AKS~\citep{tang2025adaptive} & Qwen2-VL-7B & 70.4 & 57.7 & 51.1 & 59.9 & 60.5 & -- & -- \\
WFS-SB~\citep{chen2026wfssb} & LLaVA-Video-7B & -- & -- & -- & 61.7 & 61.1 & 66.9 & -- \\
VideoTree~\citep{wang2025videotree} & GPT-4 & 67.8 & 59.9 & 54.2 & 60.6 & -- & 60.4 & 66.2 \\
VideoAgent~\citep{wang2024videoagent} & GPT-4 & 63.6 & 55.4 & 49.0 & 56.0 & 50.3 & 55.8 & 60.2 \\
Reflect-R1~\citep{chen2026reflect} & Qwen2.5-VL-7B & 73.9 & 61.0 & 55.6 & 63.5 & 62.5 & 69.8 & -- \\
LongVT\reproduced~\citep{yang2026longvt} & Qwen2.5-VL-7B & 70.2 & 61.6 & \LongVTLong & \LongVTThree & -- \\
Video-MTR\reproduced~\citep{xie2025video} & Qwen2.5-VL-7B & 71.6 & 63.8 & \MTRLong & \MTRThree & 68.8 \\
VideoSEAL\reproduced~\citep{qiu2026videoseal} & Qwen2.5-VL-7B & 72.2 & 63.3 & \SEALLong & \SEALThree & 70.2 \\
\midrule
\vsTableName\reproduced & Qwen2.5-VL-7B & \vsgain{74.4}{\BaseShort} & \vsgain{67.8}{\BaseMedium} & \vsgain{\ScaleLong}{\BaseLong} & \vsgain{\ScaleAll}{\BaseAll} & \vsgain{\ScaleLVB}{\BaseLVB} & \vsgain{\ScaleMLVU}{\BaseMLVU} & \vsgain{74.0}{\BaseEgo}\\
\vsTableName\reproduced & InternVL-2.5-8B & \vsgain{76.0}{\InternShort} & \vsgain{68.6}{\InternMedium} & \vsgain{61.2}{\InternLong} & \vsgain{68.6}{\InternAll} & \vsgain{63.6}{\InternLVB} & \vsgain{71.3}{\InternMLVU} & \vsgain{72.0}{\InternEgo}\\
\vsTableName\reproduced & LLaVA-Video-7B & \vsgain{74.6}{\LlavaShort} & \vsgain{68.2}{\LlavaMedium} & \vsgain{60.7}{\LlavaLong} & \vsgain{67.8}{\LlavaAll} & \vsgain{64.1}{\LlavaLVB} & \vsgain{72.8}{\LlavaMLVU} & \vsgain{71.2}{\LlavaEgo}\\
\bottomrule\end{tabular*}\endgroup
\caption{\textbf{Accuracy (\%) on four long video QA benchmarks.} \reproduced\ marks our runs. Green numbers show gains in percentage points over the corresponding backbone with uniform sampling.}
\label{tab:main-results}\end{table*}

\subsection{Experimental Setup}
\paragraph{Benchmarks.}
We use visual input alone. On Video-MME \citep{fu2025video}, we report accuracy for each duration group (900 questions) and overall. We evaluate LongVideoBench (LVB) Val \citep{wu2024longvideobench} on 1,337 questions and EgoSchema \citep{mangalam2023egoschema} on its 500 public questions. MLVU Dev \citep{zhou2025mlvu} reports mean accuracy over seven tasks (M-Avg, 2,174 questions).

\paragraph{Models and baselines.}
For each frozen backbone, we compare VideoScale with the same model given 128 uniformly sampled frames. Ablations use Qwen2.5-VL-7B-Instruct with greedy decoding. We run Video-MTR, LongVT and VideoSEAL on the same hardware as VideoScale.

On Video-MME, GPT-4o uses up to 384 frames and Gemini 1.5 Pro samples at 1 fps on Short and Medium and 0.5 fps on Long. AKS uses 32 frames \citep{zhang2025adardkey}. Video-R1-7B and Reflect-R1 use a 768-frame budget on Video-MME, LVB and MLVU \citep{chen2026reflect}. VideoZoomer allows up to 64 overview frames and 16 per turn over four turns. VideoAgent uses GPT-4o on LVB and MLVU, and DrVideo uses GPT-4 on EgoSchema.

\paragraph{Implementation.}
We index videos once with EVA-CLIP \citep{sun2023eva} at up to 1 fps. We fixed $B=32$ previews and $K=3$ replay intervals after tuning on a separate benchmark, LVBench \citep{wang2025lvbench}. Each interval supplies up to four frames per pass. With eight overview frames, the reader sees at most 20 frames (Appendices~A and~E).

\begin{figure*}[!t]
\begin{minipage}[t]{.48\linewidth}
\centering
\parbox[c][.79\linewidth][c]{\linewidth}{\includegraphics[width=\linewidth]{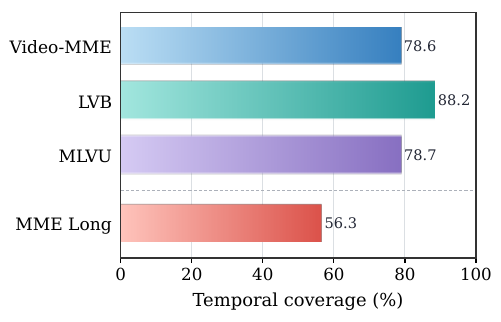}}
\caption{\textbf{Temporal coverage of the preview pool.} Bars show the mean percentage of video duration covered by the preview intervals at $B=32$. MME Long denotes the long subset of Video-MME.}
\label{fig:coverage}
\end{minipage}\hfill
\begin{minipage}[t]{.48\linewidth}
\centering
\parbox[c][.79\linewidth][c]{\linewidth}{\includegraphics[width=\linewidth]{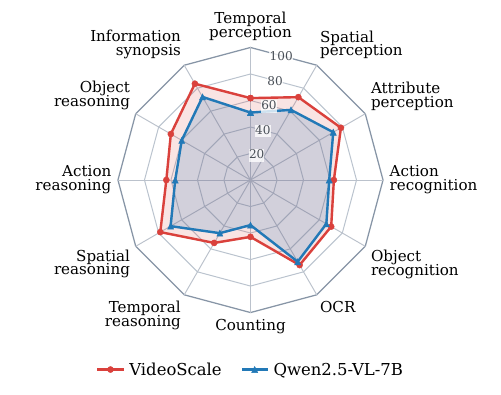}}
\caption{\textbf{Accuracy by task on Video-MME.} Each axis shows accuracy (\%) for VideoScale and uniform sampling (128 frames) with Qwen2.5-VL-7B.}
\label{fig:tasks}
\end{minipage}
\end{figure*}

\subsection{Main Results}

VideoScale improves on uniform sampling across four benchmarks and three backbones (Table~\ref{tab:main-results}). On Video-MME, all three gain most on Long (7.8 to 10.4 points).

With Qwen2.5-VL-7B, VideoScale leads Reflect-R1 by 4.4 points on Long. Its margin over VideoSEAL grows from 2.2 on Short to 4.5 on Medium and 6.3 on Long. Comparing support across previews may help isolate brief cues amid recurring scenes. Removing temporal centering causes the largest drop in Table~\ref{tab:components}.

\begin{table}[!t]\centering
\begingroup\vsResultStyle
\begin{tabular}{Z{.299}Y{.155}Y{.250}Y{.119}Y{.177}}
\toprule
\textbf{Method} & \textbf{Frames} & \textbf{Video-MME} & \textbf{LVB} & \textbf{MLVU}\\\midrule
Qwen2.5-VL-7B & 64 & \UniformSixtyFour\\
Qwen2.5-VL-7B & 128 & \BaseAll & \BaseLVB & \BaseMLVU\\
Qwen2.5-VL-7B & 512 & \UniformFiveTwelve\\
Qwen2.5-VL-7B & 768 & \UniformSevenSixtyEight\\
\midrule
Video-MTR & \MTRFrames & \MTRThree\\
LongVT & \LongVTFrames & \LongVTThree\\
VideoSEAL & \SEALFrames & \SEALThree\\
\rowcolor{vsMint}\vsTableName & \ScaleFrames & \ScaleThree\\
\bottomrule
\end{tabular}\endgroup
\caption{\textbf{Accuracy (\%) and frame usage with Qwen2.5-VL-7B.} Frames gives the uniform sampling budget or the mean cumulative frames per question, averaged equally across benchmarks.}
\label{tab:uniform}
\end{table}

\paragraph{Accuracy and frame usage.}
With Qwen2.5-VL-7B (Table~\ref{tab:uniform}), VideoScale leads across benchmarks at 94.3 frames per question versus 115.8 to 154.9 for the agents on average (Appendix~C). It exceeds 768-frame uniform sampling by 2.5 points on Video-MME, 7.8 on LVB and 0.9 on MLVU.

\subsection{Temporal Coverage and Task Performance}

With $B=32$, the indexed intervals cover 78.6\% of the Video-MME timeline on average and 56.3\% on Long (Figure~\ref{fig:coverage}). The Long subset shows the largest gain despite its lower coverage.

VideoScale improves on all 12 tasks, including both global and local judgments (Figure~\ref{fig:tasks}). Accuracy rises from 72.4\% to 83.9\% for information synopsis and from 61.1\% to 72.2\% for spatial perception.

\subsection{Ablation Studies}

\paragraph{Contributions of the three stages.}
Without temporal centering, recurring preferences influence every preview score, reducing accuracy by 4.0 to 5.3 points (Table~\ref{tab:components}). Uniform boundaries also reduce accuracy at the same interval count.

Chronological source replay contributes in two ways. Shuffling the selected intervals reduces accuracy by 2.0 to 2.9 points. Omitting source recovery and reusing the previews costs 2.2 points on LVB, with the overview and interval identities fixed (Appendix~D).

\newcommand{\fullthree}{\textbf{\ScaleAll} & \textbf{\ScaleLVB} & \textbf{\ScaleMLVU}}
\begin{table}[!t]\centering
\begingroup\vsResultStyle
\begin{tabular}{Z{.475}Y{.25}Y{.115}Y{.160}}
\toprule
\textbf{Variant}&\textbf{Video-MME}&\textbf{LVB}&\textbf{MLVU}\\
\midrule
\rowcolor{vsMint}\textbf{VideoScale} & \fullthree\\
\hspace{4pt}w/o visual transitions & 63.4 & 61.5 & 67.2\\
\hspace{4pt}w/o temporal centering & 62.2 & 59.9 & 65.3\\
\hspace{4pt}w/o chronological order & 64.8 & 61.9 & 67.7\\
\hspace{4pt}w/o source recovery & 64.0 & 61.7 & 67.6\\
\bottomrule
\end{tabular}\endgroup
\caption{\textbf{Component ablations.} Accuracy (\%) of VideoScale with Qwen2.5-VL-7B.}
\label{tab:components}
\end{table}
\newcommand{\vsSelectionTable}{%
\begin{table}[!t]\centering
\begingroup\vsResultStyle
\setlength{\tabcolsep}{1.1pt}
\begin{tabular}{Z{.417}Y{.230}Y{.090}Y{.134}Y{.129}}
\toprule
& \multicolumn{3}{c}{Accuracy (\%)} & \multicolumn{1}{c}{LVB}\\
\cmidrule(lr){2-4}\cmidrule(l){5-5}
\textbf{Selection criterion}&\textbf{Video-MME}&\textbf{LVB}&\textbf{MLVU}&\textbf{Hit@3}\\
\midrule
Random sampling & 61.2 & 57.8 & 63.5 & 54.6\\
CLIP similarity & 63.2 & 60.4 & 65.5 & 58.2\\
QA-CLIP & 64.2 & 60.9 & 67.4 & 60.5\\
VLM relevance & 64.4 & 60.8 & 66.9 & 63.5\\
\midrule
Top-two margin shift & 64.0 & 61.2 & 66.1 & 60.8\\
Entropy change & 64.3 & 60.7 & 66.5 & 62.0\\
Jensen--Shannon & 64.6 & 61.3 & 67.0 & 61.4\\
\midrule
Centered $L_2$ & 65.0 & 61.3 & 67.3 & 62.7\\
Centered $L_\infty$ & 64.8 & 61.1 & 66.8 & 65.6\\
\rowcolor{vsMint}\textbf{Evidence balance score} & \fullthree & \textbf{70.1}\\
\bottomrule
\end{tabular}\endgroup
\caption{\textbf{Interval selection criteria.} Answer accuracy (\%) on three benchmarks and temporal hit rate (Hit@3, \%) on LVB Val.}
\label{tab:policies}
\end{table}}

\paragraph{Interval selection.}
Table~\ref{tab:policies} varies the ranking rule with a fixed preview pool, replay budget and reader. On LVB, random replay raises accuracy from 52.5\% to 57.8\% on average across three seeds. The evidence balance score raises it to 63.9\%. On MLVU, random replay trails uniform sampling by 2.6 points, while the evidence balance score improves on it by 4.5 points. 

\vsSelectionTable
\paragraph{How the choices guide selection.}
QA-CLIP adapts \citet{islam2026qav} to intervals by averaging each frame's best match to a question and choice pair. VLM relevance evaluates each preview with all choices (Appendix~B). VideoScale compares each choice's local support with its mean across previews, gaining 3.0 to 3.2 points over QA-CLIP and 3.0 to 3.7 over VLM relevance.

\paragraph{Evidence balance score.}
The top-two margin can miss a shift that favors both leading choices. Jensen--Shannon divergence compares full distributions and outperforms margin and entropy changes on all three benchmarks. To isolate the group contrast in Eq.~\eqref{eq:contrast}, the last three rows of Table~\ref{tab:policies} keep the centered scores fixed. Aggregating the entire shift improves on $L_2$ by 2.4 to 3.3 points and on the largest individual shift ($L_\infty$) by 2.6 to 3.8. Appendix~D reports paired confidence intervals on LVB.

\paragraph{Temporal localization.}
On LVB, ranking by the evidence balance score instead of VLM relevance raises Hit@3 from 63.5\% to 70.1\%. Yet $L_\infty$ exceeds $L_2$ by 2.9 points in Hit@3 while trailing by 0.2 in accuracy. A selected interval can contain a reference timestamp even if the sampled frames miss the action.

\paragraph{Selection and joint reading.}
On 1,137 LVB questions with $T>3$, replacing the first interval with the fourth reduces accuracy from 63.2\% to 59.9\%. Replacing the third yields 62.8\%. On the full validation set, accuracy rises from 59.5\% with the top preview alone to 61.7\% with joint preview reading and 63.9\% with chronological source replay (Appendix~D).

\begin{table}[!t]\centering
\begingroup\vsResultStyle\setlength{\tabcolsep}{1pt}
\begin{tabular*}{\linewidth}{@{\extracolsep{\fill}}lrrrrr@{}}
\toprule
\multicolumn{6}{l}{\textit{(a) System comparison}}\\
\textbf{Method} & \textbf{Acc. (\%)} & \textbf{Calls} & \textbf{Frames} & \textbf{VT (k)} & \textbf{Time (s)}\\\midrule
Qwen2.5-VL-7B & \BaseLVB & 1 & 128 & 23.28 & 8.0\\
Video-MTR & \MTRVal & 2.13 & \MTRLVB & 39.42 & 20.5\\
LongVT & \LongVTVal & 2.23 & \LongVTLVB & 12.90 & 15.7\\
VideoSEAL & \SEALVal & 8.05 & \SEALLVB & 50.74 & 76.9\\
\rowcolor{vsMint}\textbf{VideoScale} & \ScaleLVB & 21.33 & 100.03 & 11.80 & 14.5\\
\bottomrule
\end{tabular*}
\par\smallskip
\begin{tabular}{Z{.338}Y{.127}Y{.164}Y{.159}Y{.212}}
\toprule
\multicolumn{5}{l}{\textit{(b) VideoScale by stage}}\\
\textbf{Stage} & \textbf{Calls} & \textbf{Frames} & \textbf{Time~(s)} & \textbf{Share (\%)}\\\midrule
Indexing & 0 & 0 & 10.0 & 69.0\\
Preview scoring & 20.33 & 80.68 & 2.6 & 17.9\\
Joint reading & 1 & 19.35 & 1.9 & 13.1\\
\bottomrule
\end{tabular}
\endgroup
\caption{\textbf{Cost per question on LVB Val.} Calls count MLLM requests with visual input. Frames and visual tokens (VT) are cumulative. Time includes amortized indexing.}
\label{tab:costs}
\end{table}

\begin{figure}[!t]
\centering
\includegraphics[width=\columnwidth]{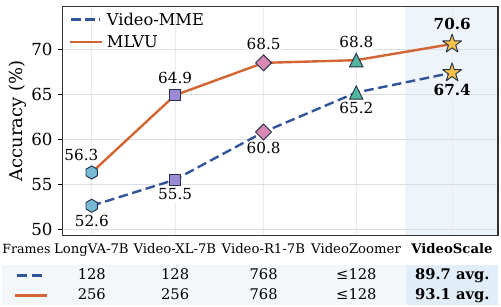}
\caption{\textbf{Accuracy and frame budgets on Video-MME and MLVU.} The rows show published frame budgets for the first three models, the upper bound for VideoZoomer and mean cumulative frames per question for VideoScale.}
\label{fig:frame-accuracy}
\end{figure}

\begin{figure*}[t]
\centering
\includegraphics[width=\textwidth]{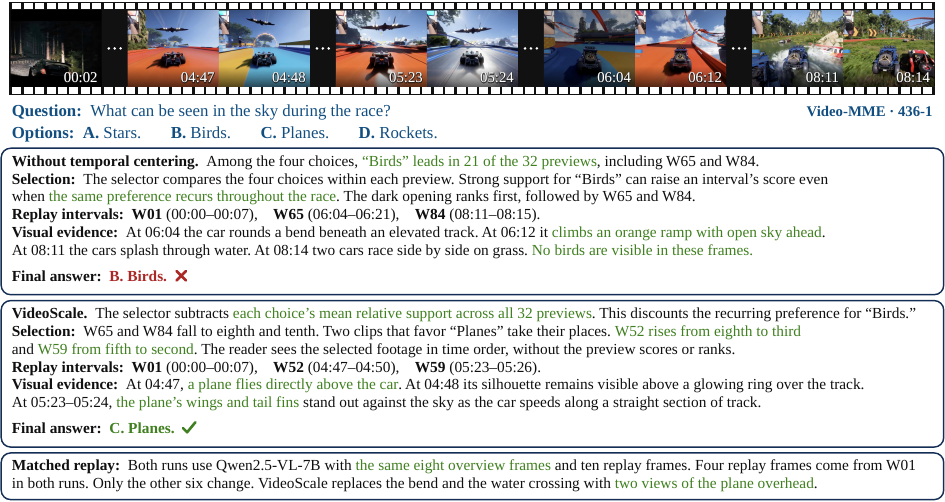}
\caption{\textbf{Effect of temporal centering on interval selection.} Both runs use the same replay budget. Temporal centering discounts the recurring preference for \emph{Birds}, allowing two views of the aircraft to replace two shots of the cars.}
\label{fig:case}
\end{figure*}
\subsection{Efficiency and Sensitivity}

LongVA-7B and Video-XL-7B use 128 frames on Video-MME and 256 on MLVU (Figure~\ref{fig:frame-accuracy}). Including previews and replay, VideoScale averages 89.7 and 93.1 frames with Qwen2.5-VL-7B. It improves on Video-XL-7B by 11.9 and 5.7 points and on VideoZoomer by 2.2 and 1.8 points, respectively.

On LVB, previews account for 80.68 frames per question and the final call for 19.35 (Table~\ref{tab:costs}). Each preview averages 3.97 frames and yields all choice scores at once. The 20.33 preview calls together take 2.6 seconds and joint reading takes 1.9. Indexing adds 10.0 seconds, explaining why VideoScale uses 49.3\% fewer visual tokens than uniform sampling yet takes 6.5 seconds longer.

LongVT processes roughly twice as many frames on LVB for a similar token count, reflecting differences in resolution and temporal grouping. VideoScale gains 8.4 points and saves 1.2 seconds per question.

\paragraph{Preview and replay budgets.}
At fixed $B$, increasing $K$ from one to three extends the same ranking and improves accuracy by 2.2 to 3.1 points. A fourth interval adds at most 0.3 (Table~\ref{tab:replay-cap}). Changing $B$ can shift the temporal mean and reorder the same intervals. Accuracy peaks at $B=32$ on all three benchmarks (Table~\ref{tab:profile-cap}).

\newcommand{\capacityHead}[1]{%
  \toprule
  \textbf{#1} & \textbf{Video-MME} & \textbf{LVB} & \textbf{MLVU}\\
  \midrule}
\begin{table}[!t]\centering
\begingroup\vsResultStyle
\begin{tabular}{Z{.387}Y{.239}Y{.16}Y{.214}}
\capacityHead{Replay budget $K$}
1 & 65.2 & 61.6 & 67.5\\
2 & 66.8 & 63.3 & 68.7\\
\rowcolor{vsMint}3 & \ScaleThree\\
4 & 67.6 & 64.0 & 70.9\\
\bottomrule
\end{tabular}\endgroup
\caption{\textbf{Replay budget.} Accuracy (\%) as $K$ varies with $B=32$. Shading marks the default.}
\label{tab:replay-cap}
\smallskip
\begingroup\vsResultStyle
\begin{tabular}{Z{.387}Y{.239}Y{.16}Y{.214}}
\capacityHead{Preview budget $B$}
16 & 65.5 & 62.1 & 68.2\\
\rowcolor{vsMint}32 & \ScaleThree\\
48 & 66.6 & 63.3 & 70.1\\
\bottomrule
\end{tabular}\endgroup
\caption{\textbf{Preview budget.} Accuracy (\%) as $B$ varies with $K=3$. Shading marks the default.}
\label{tab:profile-cap}
\end{table}

\FloatBarrier
\subsection{Qualitative Analysis}
In the racing video (Figure~\ref{fig:case}), 21 of 32 previews favor \emph{Birds}, including two shots of the cars in which no birds are visible. Without temporal centering, these two shots (W65 and W84) rank second and third. After centering, two flyovers (W59 and W52) take their places.

In W52, \emph{Planes} leads locally, yet \emph{Rockets} gains more support relative to its temporal mean (2.83 vs.\ 1.95). Together they form the strongest contrast against \emph{Stars} and \emph{Birds} (Eq.~\eqref{eq:contrast}). Their combined shift of 4.78 lifts W52 from eighth to third. The wings and tail visible during replay identify the plane.

Both runs in Figure~\ref{fig:case} use 18 frames. Without temporal centering, the reader also answers \emph{Birds} with 20 frames in the standard ablation (Table~\ref{tab:components}).

The opening scene (W01) ranks first in both selections and favors \emph{Stars}. When we replace W01 with the fourth-ranked interval (W36) and keep both flyovers, the reader still answers \emph{Planes}. Appendix~\ref{app:cases} gives three more examples.

\section{Conclusion}
VideoScale identifies decisive moments by tracking how visual evidence shifts the balance among plausible answers. A cue shared by several alternatives can guide closer inspection even when it leaves the final choice unresolved. Chronological source replay brings these moments together in context. Across four benchmarks and three frozen MLLMs, VideoScale consistently improves on uniform sampling. Under the same replay policy, it also improves on relevance ranking in both answer accuracy and temporal localization on LongVideoBench.

\clearpage
\section*{Limitations}
The evidence balance score measures the magnitude of a shift in support. Misleading cues can therefore rank highly, while consistently useful evidence may receive a low score. Future work could combine this score with a measure of sustained support for each choice.

VideoScale relies on a fixed set of answer choices, so distractor wording may affect selection. For open-ended questions, a model could generate candidates from the overview and refine them during replay.

VideoScale uses vision alone. Dialogue could help locate events mentioned in speech. Brief actions can also fall between previews (Figure~\ref{fig:missed-action}). A second pass guided by the question could target gaps in the initial coverage.

\bibliography{references}

@misc{cheng2024videollama,
  title={{VideoLLaMA 2}: Advancing spatial-temporal modeling and audio understanding in {Video-LLMs}},
  author={Cheng, Zesen and Leng, Sicong and Zhang, Hang and Xin, Yifei and Li, Xin and Chen, Guanzheng and Zhu, Yongxin and Zhang, Wenqi and Luo, Ziyang and Zhao, Deli and others},
  eprint={2406.07476},
  archivePrefix={arXiv},
  year={2024}
}

@article{li2024llava,
  title={{LLaVA-OneVision}: Easy visual task transfer},
  author={Li, Bo and Zhang, Yuanhan and Guo, Dong and Zhang, Renrui and Li, Feng and Zhang, Hao and Zhang, Kaichen and Zhang, Peiyuan and Li, Yanwei and Liu, Ziwei and others},
  journal={{TMLR}},
  year={2025}
}

@misc{bai2025qwen25vltechnicalreport,
      title={{Qwen2.5-VL} Technical Report}, 
      author={Shuai Bai and Keqin Chen and Xuejing Liu and Jialin Wang and Wenbin Ge and Sibo Song and Kai Dang and Peng Wang and Shijie Wang and Jun Tang and Humen Zhong and Yuanzhi Zhu and Mingkun Yang and Zhaohai Li and Jianqiang Wan and Pengfei Wang and Wei Ding and Zheren Fu and Yiheng Xu and Jiabo Ye and Xi Zhang and Tianbao Xie and Zesen Cheng and Hang Zhang and Zhibo Yang and Haiyang Xu and Junyang Lin},
      year={2025},
      eprint={2502.13923},
      archivePrefix={arXiv},
      primaryClass={cs.CV},
      url={https://arxiv.org/abs/2502.13923}, 
}

@inproceedings{luo2026video,
  title={{Video-RAG}: Visually-aligned retrieval-augmented long video comprehension},
  author={Luo, Yongdong and Zheng, Xiawu and Li, Guilin and Yin, Shukang and Lin, Haojia and Fu, Chaoyou and Huang, Jinfa and Ji, Jiayi and Chao, Fei and Luo, Jiebo and Ji, Rongrong},
  booktitle={{NeurIPS}},
  volume={38},
  doi={10.52202/085713-5602},
  year={2025}
}

@inproceedings{ma2025drvideo,
  title={{DrVideo}: Document retrieval based long video understanding},
  author={Ma, Ziyu and Gou, Chenhui and Shi, Hengcan and Sun, Bin and Li, Shutao and Rezatofighi, Hamid and Cai, Jianfei},
  booktitle={Proceedings of {CVPR}},
  pages={18936--18946},
  year={2025}
}

@inproceedings{wang2024videoagent,
  title={{VideoAgent}: Long-form video understanding with large language model as agent},
  author={Wang, Xiaohan and Zhang, Yuhui and Zohar, Orr and Yeung-Levy, Serena},
  booktitle={Proceedings of {ECCV}},
  pages={58--76},
  year={2024},
  organization={Springer}
}

@inproceedings{wang2025videotree,
  title={{VideoTree}: Adaptive tree-based video representation for {LLM} reasoning on long videos},
  author={Wang, Ziyang and Yu, Shoubin and Stengel-Eskin, Elias and Yoon, Jaehong and Cheng, Feng and Bertasius, Gedas and Bansal, Mohit},
  booktitle={Proceedings of {CVPR}},
  pages={3272--3283},
  year={2025}
}

@inproceedings{yang2026longvt,
  title={{LongVT}: Incentivizing ``Thinking with Long Videos'' via native tool calling},
  author={Yang, Zuhao and Wang, Sudong and Zhang, Kaichen and Wu, Keming and Leng, Sicong and Zhang, Yifan and Li, Bo and Qin, Chengwei and Lu, Shijian and Li, Xingxuan and Bing, Lidong},
  booktitle={Proceedings of {CVPR}},
  pages={33816--33826},
  year={2026}
}

@misc{yang2026videodetective,
  title={{VideoDetective}: Clue hunting via both extrinsic query and intrinsic relevance for long video understanding},
  author={Yang, Ruoliu and Wu, Chu and Shan, Caifeng and He, Ran and Fu, Chaoyou},
  eprint={2603.22285},
  archivePrefix={arXiv},
  year={2026}
}

@inproceedings{qiu2026videoseal,
  title={{VideoSEAL}: Mitigating evidence misalignment in agentic long video understanding by decoupling answer authority},
  author={Qiu, Chenhao and Zhang, Yechao and Luo, Xin and Song, Shien and Liu, Xusheng},
  booktitle={Proceedings of {ICML}},
  series={{PMLR}},
  volume={306},
  pages={102375--102407},
  year={2026}
}

@inproceedings{tang2025adaptive,
  title={Adaptive keyframe sampling for long video understanding},
  author={Tang, Xi and Qiu, Jihao and Xie, Lingxi and Tian, Yunjie and Jiao, Jianbin and Ye, Qixiang},
  booktitle={Proceedings of {CVPR}},
  pages={29118--29128},
  year={2025}
}

@inproceedings{xue2025adavideorag,
  title={{AdaVideoRAG}: Omni-contextual adaptive retrieval-augmented efficient long video understanding},
  author={Xue, Zhucun and Zhang, Jiangning and Xie, Xurong and Cai, Yuxuan and Liu, Yong and Li, Xiangtai and Tao, Dacheng},
  booktitle={{NeurIPS}},
  volume={38},
  year={2025}
}

@misc{sun2023eva,
  title={{EVA-CLIP}: Improved training techniques for {CLIP} at scale},
  author={Sun, Quan and Fang, Yuxin and Wu, Ledell and Wang, Xinlong and Cao, Yue},
  eprint={2303.15389},
  archivePrefix={arXiv},
  year={2023}
}

@article{virtanen2020scipy,
  title={{SciPy} 1.0: Fundamental algorithms for scientific computing in {Python}},
  author={Virtanen, Pauli and Gommers, Ralf and Oliphant, Travis E and Haberland, Matt and Reddy, Tyler and Cournapeau, David and Burovski, Evgeni and Peterson, Pearu and Weckesser, Warren and Bright, Jonathan and others},
  journal={Nature Methods},
  volume={17},
  number={3},
  pages={261--272},
  year={2020},
  doi={10.1038/s41592-019-0686-2}
}

@article{mangalam2023egoschema,
  title={{EgoSchema}: A diagnostic benchmark for very long-form video language understanding},
  author={Mangalam, Karttikeya and Akshulakov, Raiymbek and Malik, Jitendra},
  journal={{NeurIPS}},
  volume={36},
  pages={46212--46244},
  year={2023}
}

@inproceedings{fu2025video,
  title={{Video-MME}: The first-ever comprehensive evaluation benchmark of multi-modal {LLMs} in video analysis},
  author={Fu, Chaoyou and Dai, Yuhan and Luo, Yongdong and Li, Lei and Ren, Shuhuai and Zhang, Renrui and Wang, Zihan and Zhou, Chenyu and Shen, Yunhang and Zhang, Mengdan and others},
  booktitle={Proceedings of {CVPR}},
  pages={24108--24118},
  year={2025}
}

@article{wu2024longvideobench,
  title={{LongVideoBench}: A benchmark for long-context interleaved video-language understanding},
  author={Wu, Haoning and Li, Dongxu and Chen, Bei and Li, Junnan},
  journal={{NeurIPS}},
  volume={37},
  pages={28828--28857},
  year={2024}
}

@inproceedings{zhou2025mlvu,
  title={{MLVU}: Benchmarking multi-task long video understanding},
  author={Zhou, Junjie and Shu, Yan and Zhao, Bo and Wu, Boya and Liang, Zhengyang and Xiao, Shitao and Qin, Minghao and Yang, Xi and Xiong, Yongping and Zhang, Bo and others},
  booktitle={Proceedings of {CVPR}},
  pages={13691--13701},
  year={2025}
}

@misc{team2024gemini,
  title={{Gemini 1.5}: Unlocking multimodal understanding across millions of tokens of context},
  author={{Gemini Team} and Georgiev, Petko and Lei, Ving Ian and Burnell, Ryan and Bai, Libin and Gulati, Anmol and Tanzer, Garrett and Vincent, Damien and Pan, Zhufeng and Wang, Shibo and others},
  eprint={2403.05530},
  archivePrefix={arXiv},
  year={2024}
}

@misc{hurst2024gpt,
  title={{GPT-4o} system card},
  author={Hurst, Aaron and Lerer, Adam and Goucher, Adam P and Perelman, Adam and Ramesh, Aditya and Clark, Aidan and Ostrow, AJ and Welihinda, Akila and Hayes, Alan and Radford, Alec and others},
  eprint={2410.21276},
  archivePrefix={arXiv},
  year={2024}
}

@inproceedings{li2024mvbench,
  title={{MVBench}: A comprehensive multi-modal video understanding benchmark},
  author={Li, Kunchang and Wang, Yali and He, Yinan and Li, Yizhuo and Wang, Yi and Liu, Yi and Wang, Zun and Xu, Jilan and Chen, Guo and Luo, Ping and others},
  booktitle={Proceedings of {CVPR}},
  pages={22195--22206},
  year={2024}
}

@article{zhang2024llava,
  title={{LLaVA-Video}: Video instruction tuning with synthetic data},
  author={Zhang, Yuanhan and Wu, Jinming and Li, Wei and Li, Bo and Ma, Zejun and Liu, Ziwei and Li, Chunyuan},
  journal={{TMLR}},
  year={2025}
}

@misc{chen2024expanding,
  title={Expanding performance boundaries of open-source multimodal models with model, data, and test-time scaling},
  author={Chen, Zhe and Wang, Weiyun and Cao, Yue and Liu, Yangzhou and Gao, Zhangwei and Cui, Erfei and Zhu, Jinguo and Ye, Shenglong and Tian, Hao and Liu, Zhaoyang and others},
  eprint={2412.05271},
  archivePrefix={arXiv},
  year={2024}
}

@inproceedings{ouyang2026conan,
  title={Conan: Progressive learning to reason like a detective over multi-scale visual evidence},
  author={Ouyang, Kun and Liu, Yuanxin and Yao, Linli and Cai, Yishuo and Zhou, Hao and Meng, Fandong and Zhou, Jie and Sun, Xu},
  booktitle={Proceedings of {CVPR}},
  pages={41089--41099},
  year={2026}
}

@inproceedings{xie2025video,
  title={{Video-MTR}: Reinforced multi-turn reasoning for long video understanding},
  author={Xie, Yuan and Chen, Tianshui and Ge, Zheng and Ni, Lionel},
  booktitle={Proceedings of {ICML}},
  series={{PMLR}},
  volume={306},
  pages={139305--139322},
  year={2026}
}

@inproceedings{liu2025videomind,
  title={{VideoMind}: A {Chain-of-LoRA} agent for temporal-grounded video reasoning},
  author={Liu, Ye and Lin, Kevin Qinghong and Chen, Chang Wen and Shou, Mike Zheng},
  booktitle={Proceedings of {ICLR}},
  year={2026}
}

@inproceedings{feng2026video,
  title={{Video-R1}: Reinforcing video reasoning in {MLLMs}},
  author={Feng, Kaituo and Gong, Kaixiong and Li, Bohao and Guo, Zonghao and Wang, Yibing and Peng, Tianshuo and Wu, Junfei and Zhang, Xiaoying and Wang, Benyou and Yue, Xiangyu},
  booktitle={{NeurIPS}},
  volume={38},
  year={2025}
}

@article{zhang2024long,
  title={Long context transfer from language to vision},
  author={Zhang, Peiyuan and Zhang, Kaichen and Li, Bo and Zeng, Guangtao and Yang, Jingkang and Zhang, Yuanhan and Wang, Ziyue and Tan, Haoran and Li, Chunyuan and Liu, Ziwei},
  journal={{TMLR}},
  year={2025}
}

@inproceedings{shu2025video,
  title={{Video-XL}: Extra-long vision language model for hour-scale video understanding},
  author={Shu, Yan and Liu, Zheng and Zhang, Peitian and Qin, Minghao and Zhou, Junjie and Liang, Zhengyang and Huang, Tiejun and Zhao, Bo},
  booktitle={Proceedings of {CVPR}},
  pages={26160--26169},
  year={2025}
}

@inproceedings{he2025framethinker,
  title={{FrameThinker}: Learning to think with long videos via multi-turn frame spotlighting},
  author={He, Zefeng and Qu, Xiaoye and Li, Yafu and Huang, Siyuan and Liu, Daizong and Cheng, Yu},
  booktitle={Proceedings of {ICLR}},
  year={2026}
}

@inproceedings{guo2025logicframes,
  title={{Logic-in-Frames}: Dynamic Keyframe Search via Visual Semantic-Logical Verification for Long Video Understanding},
  author={Guo, Weiyu and Chen, Ziyang and Wang, Shaoguang and He, Jianxiang and Xu, Yijie and Ye, Jinhui and Sun, Ying and Xiong, Hui},
  booktitle={{NeurIPS}},
  volume={38},
  year={2025},
  url={https://proceedings.neurips.cc/paper_files/paper/2025/file/b432bc78522b3230f30f16e7c0f3ab98-Paper-Conference.pdf}
}

@inproceedings{chen2026wfssb,
  title={Wavelet-based Frame Selection by Detecting Semantic Boundary for Long Video Understanding},
  author={Chen, Wang and Zeng, Yuhui and Luo, Yongdong and Xie, Tianyu and Lin, Luojun and Ji, Jiayi and Zhang, Yan and Zheng, Xiawu},
  booktitle={Proceedings of {CVPR}},
  year={2026},
  url={https://arxiv.org/abs/2603.00512}
}

@inproceedings{wang2025lvbench,
  author = {Wang, Weihan and He, Zehai and Hong, Wenyi and Cheng, Yean and Zhang, Xiaohan and Qi, Ji and Ding, Ming and Gu, Xiaotao and Huang, Shiyu and Xu, Bin and Dong, Yuxiao and Tang, Jie},
  title = {{LVBench}: An Extreme Long Video Understanding Benchmark},
  booktitle = {Proceedings of {ICCV}},
  pages = {22958--22967},
  year = {2025}
}

@book{aitchison1986compositional,
  author = {Aitchison, John},
  title = {The Statistical Analysis of Compositional Data},
  publisher = {Chapman and Hall},
  address = {London},
  year = {1986}
}

@misc{islam2026qav,
  author = {Islam, Md. Safayet and Sarkar, Dilip and Liang, Liang},
  title = {Query-aligned video frame selection for long video understanding},
  year = {2026},
  eprint = {2609.31668},
  archivePrefix = {arXiv},
  url = {https://arxiv.org/abs/2609.31668}
}

@inproceedings{yao2025gens,
  title={Generative Frame Sampler for Long Video Understanding},
  author={Yao, Linli and Wu, Haoning and Ouyang, Kun and Zhang, Yuanxing and Xiong, Caiming and Chen, Bei and Sun, Xu and Li, Junnan},
  booktitle={Findings of {ACL} 2025},
  year={2025},
  address={Vienna, Austria},
  publisher={Association for Computational Linguistics},
  pages={17900--17917},
  doi={10.18653/v1/2025.findings-acl.921}
}

@article{zhang2025adardkey,
  title={{AdaRD-Key}: Adaptive relevance-diversity keyframe sampling for long-form video understanding},
  author={Zhang, Xian and Wu, Zexi and Li, Zinuo and Xu, Hongming and Gong, Luqi and Boussaid, Farid and Werghi, Naoufel and Bennamoun, Mohammed},
  journal={arXiv preprint arXiv:2510.02778},
  year={2025}
}

@inproceedings{chen2026reflect,
  title={{Reflect-R1}: Evidence-driven reflection for self-correction in long video understanding},
  author={Chen, Shuimu and Chen, Yuteng and Guan, Yuanshen and Cheng, Zebang and Zhang, Zeyu and Qin, Shengqian and Xia, Bin and Li, Jiaran and Yang, Wenming and Ma, Fei},
  booktitle={Proceedings of {ECCV}},
  url={https://arxiv.org/abs/2606.27922},
  year={2026}
}

@inproceedings{ding2026videozoomer,
  title={{VideoZoomer}: Reinforcement-learned temporal focusing for long video reasoning},
  author={Ding, Yang and Lai, Xin and Zhang, Yizhen and Li, Wei and Chu, Ruihang and Yang, Yujiu},
  booktitle={Proceedings of {ICLR}},
  year={2026},
  url={https://proceedings.iclr.cc/paper_files/paper/2026/hash/221b2665260a582f7eb821b9871e8001-Abstract-Conference.html}
}

@inproceedings{zhang2026eva,
  title={{EVA}: Efficient reinforcement learning for end-to-end video agent},
  author={Zhang, Yaolun and Wang, Ruohui and Wang, Jiahao and Tang, Yepeng and Zheng, Xuanyu and Duan, Haonan and Lu, Hao and Deng, Hanming and Lu, Lewei},
  booktitle={Proceedings of {CVPR}},
  year={2026},
  url={https://openaccess.thecvf.com/content/CVPR2026/papers/Zhang_EVA_Efficient_Reinforcement_Learning_for_End-to-End_Video_Agent_CVPR_2026_paper.pdf}
}

@inproceedings{hu2026framescout,
  author={Hu, Haonan and Chen, Shuhao and Jiang, Weisen and Gao, Lizhao and Kwok, James and Zhang, Yu},
  title={{FrameScout}: Scouting Query-Relevant Frames for Long Video Understanding},
  booktitle={{NeurIPS}},
  year={2026},
  url={https://arxiv.org/abs/2610.23975}
}

@inproceedings{liu2026trace,
  author={Liu, Pengyiang and Niu, Junbo and Hu, Xiaoyang and Shi, Zhongyue and Wang, Zitian and Huang, Linjiang and Liu, Si},
  title={{TRACE}: Temporal Retrieval with Anchored and Convergent Evidence for Long-Horizon Video Understanding},
  booktitle={Proceedings of {EMNLP}},
  year={2026},
  pages={59693--59708},
  doi={10.18653/2026.emnlp-main.2626},
  url={https://aclanthology.org/2026.emnlp-main.2626/}
}

@inproceedings{zeng2026videoo3,
  author={Zeng, Xiangyu and Zhang, Zhiqiu and Zhu, Yuhan and Li, Xinhao and Wang, Zikang and Ma, Changlian and Zhang, Qingyu and Huang, Zizheng and Ouyang, Kun and Jiang, Tianxiang and Yan, Ziang and Wang, Yi and Zhang, Hongjie and Wang, Yali and Wang, Limin},
  title={{Video-o3}: Native Interleaved Clue Seeking for Long Video Multi-Hop Reasoning},
  booktitle={Proceedings of {ICML}},
  year={2026},
  series={{PMLR}},
  volume={306},
  pages={153787--153813},
  url={https://proceedings.mlr.press/v306/zeng26y.html}
}

@inproceedings{chen2026memdreamer,
  author={Chen, Cong and Gan, Guo and Ji, Kaixiang and Zhang, Zhaoyang and Yang, Zhen and Yao, Guangming and Chen, Hao and Chen, Jingdong and Yuan, Yi and Shen, Chunhua},
  title={{MemDreamer}: Decoupling Perception and Reasoning for Long Video Understanding via Agentic Hierarchical Graph Memory},
  booktitle={Proceedings of {EMNLP}},
  year={2026},
  pages={6131--6151},
  doi={10.18653/2026.emnlp-main.270},
  url={https://aclanthology.org/2026.emnlp-main.270/}
}

@inproceedings{pan2026timesearch,
  author={Pan, Junwen and Zhang, Qizhe and Zhang, Rui and Lu, Ming and Wan, Xin and Zhang, Yuan and Liu, Chang and She, Qi},
  title={{TimeSearch-R}: Adaptive Temporal Search for Long-Form Video Understanding via Self-Verification Reinforcement Learning},
  booktitle={Proceedings of {ICLR}},
  year={2026},
  url={https://proceedings.iclr.cc/paper_files/paper/2026/hash/0e67986ab678831d458b73be1bb68307-Abstract-Conference.html}
}
\clearpage
\appendix
\captionsetup{hypcap=false}
\newcommand{\field}[1]{\textcolor{vsBlue}{\{#1\}}}
\newcommand{\promptpart}[1]{\par\smallskip\noindent\textbf{#1}\par\nobreak}
\newcommand{\promptcard}[5]{%
  \par\medskip\noindent\begin{minipage}{\linewidth}
  \setlength{\fboxrule}{.5pt}\setlength{\fboxsep}{0pt}%
  \fcolorbox{#1!65!black}{#1!3!white}{%
    \begin{minipage}{\dimexpr\linewidth-2\fboxrule\relax}
    \colorbox{#1!15!white}{\parbox{\linewidth}{\vspace{3.5pt}\hspace{6pt}\normalsize\bfseries #2\strut\par\vspace{3.5pt}}}%
    \par\nointerlineskip{\color{#1!65!black}\hrule height .5pt}
    \vspace{5pt}\noindent\hspace{6pt}%
    \begin{minipage}{\dimexpr\linewidth-12pt\relax}
    \fontsize{10}{11.6}\selectfont\raggedright #3
    \end{minipage}\par\vspace{5pt}
    \end{minipage}}%
  \captionof{figure}{#4}\label{#5}
  \end{minipage}\par}
\definecolor{vsViolet}{RGB}{112,76,151}

\section{VideoScale Inference}
\label{app:implementation}
\newcounter{vsalgorithm}
Algorithm~\ref{alg:videoscale} builds the index once per video. We extract EVA-CLIP features at up to 1 fps, smooth the transition scores over five seconds and detect peaks at least three positions apart, with no minimum prominence.

\paragraph{Frame sampling.}
We select the frame closest to the interval's mean feature and add frames from an eight-point temporal grid, keeping up to four distinct frames. The overview contains eight uniformly spaced frames. For replay, we initially exclude overview frames and select the representative if available. We then add the frame farthest in time from its nearest covered position, repeating until we have four frames or exhaust the pool. If we obtain fewer than four, we repeat the selection on the full interval, allowing overlap with the overview. Preview, overview and replay frames use nominal scales of 336, 448 and 672 pixels, respectively.

\begin{center}
\begin{minipage}{\linewidth}
\hrule
\smallskip
\noindent\textbf{Algorithm~\refstepcounter{vsalgorithm}\thevsalgorithm\label{alg:videoscale}}\quad VideoScale inference\par
\smallskip\hrule\smallskip
\small
\noindent\textbf{Input} Video $V$, frozen model $F$, question $q_{\mathrm{text}}$, $C$ choices $\mathcal A$, preview budget $B$ (default 32) and replay budget $K$ (default 3).
\par\noindent\textbf{Output} A single answer label.\par
\smallskip
\noindent\textbf{Once per video}\par
\begin{algorithmic}[1]
\STATE Extract normalized visual features $x_i$.
\STATE $d_i\gets 1-x_i^{\mathsf T}x_{i+1}$
\STATE Split $V$ into $N$ intervals at smoothed peaks.
\STATE $T\gets\min(B,N)$
\STATE $\mathcal W\gets T$ evenly spaced interval indices
\STATE Store $(u_w,\tau_w,\pi_w)$ for each $w\in\mathcal W$.
\STATE $\mathcal V_{\mathrm g}\gets$ uniform overview of $V$
\item[] \textbf{Per question}
\FOR{$w\in\mathcal W$}
  \STATE $\ell_w\gets$ label logits of $F(\tau_w,u_w,q_{\mathrm{text}},\mathcal A)$
  \STATE $z_w\gets\log\!\big(\mathrm{softmax}(\ell_w)\big)$ over $\mathcal A$
  \STATE $q_{w,c}\gets z_{w,c}-\frac{1}{C}\sum_{j=1}^{C} z_{w,j}$ for all $c$
\ENDFOR
\STATE $\mu_c\gets\frac{1}{T}\sum_{w\in\mathcal W} q_{w,c}$ for all $c$
\STATE $r_{w,c}\gets q_{w,c}-\mu_c$ for all $w,c$
\STATE $m_w\gets\frac{1}{2}\sum_{c=1}^{C}|r_{w,c}|$ for all $w$
\STATE $k\gets\min(K,T)$
\STATE $\mathcal S_K\gets$ indices of the $k$ largest scores
\STATE $\mathcal V_{\mathrm{src}}\gets$ empty sequence
\FOR{$w\in\mathcal S_K$ in chronological order}
  \STATE $v_w\gets$ source view recovered via $\pi_w$
  \STATE Append $(\tau_w,v_w)$ to $\mathcal V_{\mathrm{src}}$.
\ENDFOR
\RETURN $F(\mathcal V_{\mathrm g},\mathcal V_{\mathrm{src}},q_{\mathrm{text}},\mathcal A)$
\end{algorithmic}
\smallskip\hrule
\end{minipage}
\end{center}

On LVB Val, 48, 103 and 49 questions have one, two and three candidate intervals, respectively. We replay all intervals for these 200 questions (15.0\%). For the other 1,137 (85.0\%), the ranking determines which three intervals enter replay.

\newpage
\section{Interval Selection Criteria}
\label{app:controls}
\paragraph{Random sampling.}
We draw $k=\min(K,T)$ intervals without replacement. Accuracy across three seeds ranges from 61.0 to 61.4\% on Video-MME, 57.7 to 57.9\% on LVB and 63.3 to 63.6\% on MLVU.

\paragraph{Relevance.}
CLIP averages frame similarities to the question. QA-CLIP averages the best match to any question and choice pair over the preview frames. Given the same preview, question and choices, the VLM scores relevance by the probability of \emph{Yes} normalized over \emph{Yes} and \emph{No}.

\paragraph{Changes in answer distributions.}
For margin and entropy we rank by $|s_w-\bar s|$, where $\bar s$ averages over previews. We use the gap between the two largest label logits or the entropy of the choice distribution $p_w$. For Jensen--Shannon divergence, let $\bar p$ be the mean distribution and $h_w=(p_w+\bar p)/2$. The score is
\[
\tfrac12 D_{\mathrm{KL}}(p_w\Vert h_w)+\tfrac12 D_{\mathrm{KL}}(\bar p\Vert h_w).
\]
\textbf{Centered norms.} We score the same residuals by $\|r_{w,:}\|_2$ or $\max_c |r_{w,c}|$ in place of $\tfrac12\|r_{w,:}\|_1$.

\section{Evaluation Protocol}
\label{app:cost}
For each video, temporal coverage is the duration of the union of intervals selected for preview divided by the video duration. For each question, Hit@3 counts a hit if any selected interval contains a reference timestamp. Both metrics exclude the overview.

Table~\ref{tab:frames-by-benchmark} counts all frames sent to the MLLM, including repeated inputs. Table~2 weights the three benchmarks equally. In Qwen2.5-VL a grid of $t\times h\times w$ patches yields $thw/4$ visual tokens after spatial merging. We divide the total time for indexing and inference by the number of questions, indexing each video once.

\begin{center}
\begin{minipage}{\linewidth}
\centering\small
\setlength{\tabcolsep}{2pt}
\begin{tabular*}{\linewidth}{@{\extracolsep{\fill}}lrrr@{}}
\toprule
Method & Video-MME & LVB & MLVU\\
\midrule
Video-MTR & \MTRMME & \MTRLVB & \MTRMLVU\\
LongVT & \LongVTMME & \LongVTLVB & \LongVTMLVU\\
VideoSEAL & \SEALMME & \SEALLVB & \SEALMLVU\\
VideoScale & \VSMetric{\FramesMME} & \VSMetric{\FramesLVB} & \VSMetric{\FramesMLVU}\\
\bottomrule
\end{tabular*}
\captionof{table}{\textbf{Frame usage by benchmark.} Mean number of frames per question across all MLLM calls.}
\label{tab:frames-by-benchmark}
\end{minipage}
\end{center}

\clearpage
\section{Selection and Answering on LVB}
\label{app:transfer}

\paragraph{Reading the selected intervals.}
For each of the 1,337 questions we fix the selected intervals. Of 3,812 selected previews, 1,649 (43.3\%) favor an incorrect choice. Table~\ref{tab:local-diagnostics} compares four ways to answer. The first two use the top preview or the mean choice probabilities. The other two read the selected intervals jointly with the same global overview.

\begin{center}
\begin{minipage}{\linewidth}
\centering\small
\begin{tabular*}{\linewidth}{@{\extracolsep{\fill}}lcr@{}}
\toprule
Answering strategy & Final call & Acc. (\%)\\
\midrule
Top preview & No & 59.5\\
Mean probability & No & 60.8\\
Joint reading of previews & Yes & 61.7\\
\textbf{Source replay} & Yes & \textbf{63.9}\\
\bottomrule
\end{tabular*}
\captionof{table}{\textbf{Answering strategies on LVB Val.} All four strategies use the same selected intervals.}
\label{tab:local-diagnostics}
\end{minipage}
\end{center}

\paragraph{Replacing a selected interval.}
For the 1,137 questions with $T>3$, we replace either the first or the third interval in the ranking with the fourth. We keep the overview fixed and replay the three intervals in temporal order. Accuracy drops by 3.3 points when we replace the first-ranked interval and by 0.4 when we replace the third (Table~\ref{tab:replace}). Replacing the third-ranked interval instead of the first yields 33 more correct answers (714 vs.\ 681).

\begin{center}
\begin{minipage}{\linewidth}
\centering\small
\setlength{\tabcolsep}{2pt}
\begin{tabular*}{\linewidth}{@{\extracolsep{\fill}}lrrr@{}}
\toprule
Ranks retained & Correct & Acc. (\%) & $\Delta$ (pp)\\
\midrule
$1,2,3$ & 719 & 63.2 & --\\
$2,3,4$ & 681 & 59.9 & $-3.3$\\
$1,2,4$ & 714 & 62.8 & $-0.4$\\
\bottomrule
\end{tabular*}
\captionof{table}{\textbf{Interval replacement on LVB Val.} We replace one of the top three intervals with the fourth on questions with $T>3$.}
\label{tab:replace}
\end{minipage}
\end{center}

\paragraph{Paired comparisons.}
We resample the 753 videos in LVB Val with replacement 10,000 times, retaining all questions for each sampled video. For each draw, we subtract the comparison method's accuracy from that of VideoScale on the same questions. Table~\ref{tab:paired} reports the 2.5th and 97.5th percentiles for each comparison.

\begin{center}
\begin{minipage}{\linewidth}
\centering\small
\setlength{\tabcolsep}{2pt}
\begin{tabular*}{\linewidth}{@{\extracolsep{\fill}}lrc@{}}
\toprule
Comparison method & $\Delta$ (pp) & 95\% CI (pp)\\
\midrule
w/o temporal centering & $+4.0$ & $[2.2,\,5.9]$\\
VLM relevance & $+3.1$ & $[1.4,\,5.2]$\\
QA-CLIP & $+3.0$ & $[0.9,\,4.8]$\\
Centered $L_2$ & $+2.6$ & $[0.5,\,4.7]$\\
Centered $L_\infty$ & $+2.8$ & $[0.7,\,4.6]$\\
\bottomrule
\end{tabular*}
\captionof{table}{\textbf{Accuracy gains on LVB Val.} Differences and paired bootstrap intervals are in percentage points.}
\label{tab:paired}
\end{minipage}
\end{center}

\newpage
\section{Prompt Templates}
\label{app:prompts}
We use one call per timestamped preview and keep the same single-token labels across previews. We score all labels at the first answer position (Figure~\ref{fig:profiling-prompt}). The final call presents the selected intervals together (Figure~\ref{fig:source-replay-prompt}).

\promptcard{vsBlue}{Preview scoring}{%
\textbf{Role}\par
You are a visual evidence assessor for long-video question answering.
\promptpart{Visual evidence}
The following frames are sampled in temporal order from one source interval.\par
\field{Interval start and end times}\par
\field{Preview frames}
\promptpart{Question}
\field{Question}
\promptpart{Answer candidates}
\field{Labeled answer choices}
\promptpart{Task}
Treat this interval as local visual evidence. Compare all candidates and identify the candidate most directly supported by the visible content. Do not assume that this interval provides a complete account of the video.
\promptpart{Response format}
Output exactly one candidate label. Do not provide an explanation.
}{\textbf{Prompt for preview scoring.} Each preview is scored independently.}{fig:profiling-prompt}

\promptcard{vsTeal}{Joint reading}{%
\textbf{Role}\par
You are a video question answering assistant.
\promptpart{Visual evidence}
\field{Global overview frames}\par
\field{Start and end times of each selected interval, followed by its source frames}
\promptpart{Question}
\field{Question}
\promptpart{Answer candidates}
\field{Labeled answer choices}
\promptpart{Task}
Use the global overview to understand the broader context and jointly interpret the source intervals in their presented temporal order. Select the final answer best supported by the complete visual input.
\promptpart{Response format}
Output exactly one candidate label. Do not provide an explanation.
}{\textbf{Prompt for joint reading.} The reader sees the overview and selected intervals.}{fig:source-replay-prompt}

\begin{figure*}[!b]
\centering
\includegraphics[width=\linewidth]{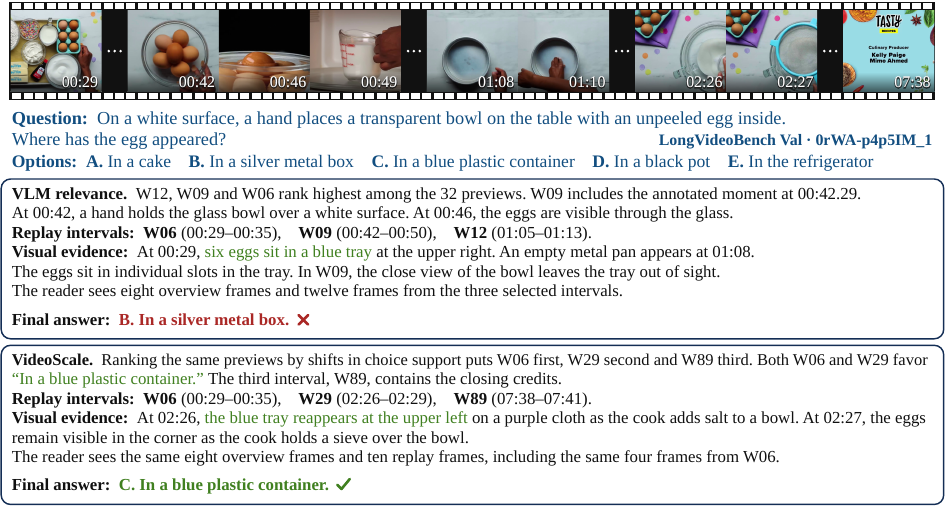}
\caption{\textbf{Evidence across distant intervals on LongVideoBench.} The question refers to an egg in a bowl. Two views of the tray show where else the egg appears.}
\label{fig:egg}
\bigskip
\includegraphics[width=\linewidth]{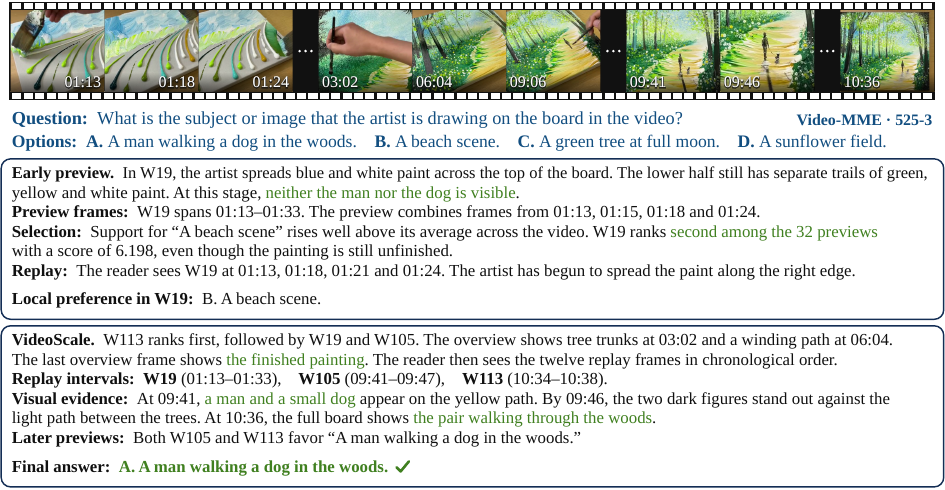}
\caption{\textbf{Resolving ambiguous visual evidence on Video-MME.} The early brushstrokes suggest a beach scene. Later views reveal the subject of the completed painting.}
\label{fig:painting}
\end{figure*}
\newpage
\section{Additional Qualitative Examples}
\label{app:cases}
\begin{figure*}[!t]
\centering
\includegraphics[width=\linewidth]{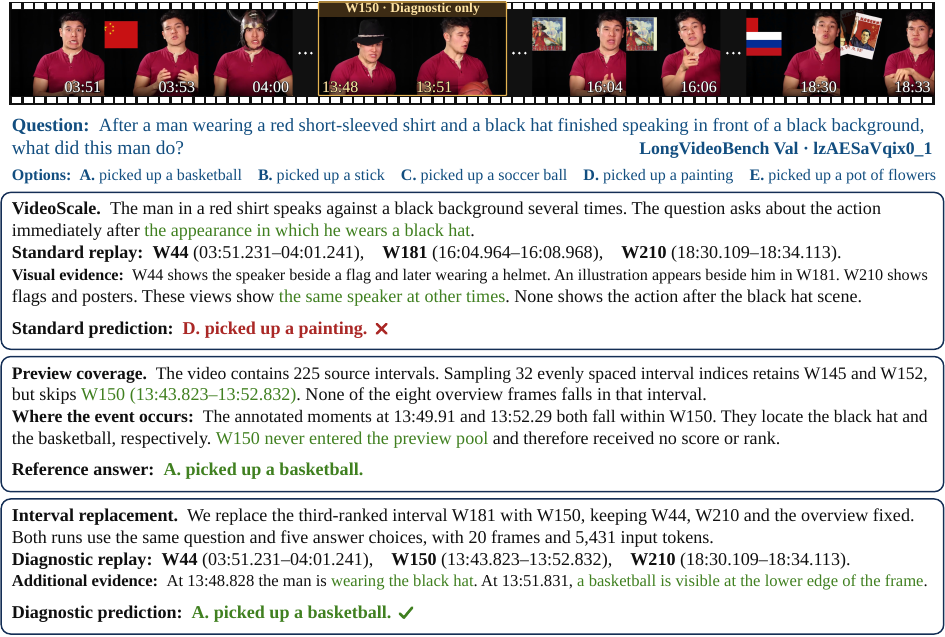}
\caption{\textbf{Failure due to incomplete temporal coverage on LongVideoBench.} The preview pool omits the interval containing the action. The gold outline marks the interval used in the diagnostic replay.}
\label{fig:missed-action}
\end{figure*}
In Figure~\ref{fig:egg}, the annotated times identify the egg in the question. The answer depends on where else the egg appears. The relevance baseline retrieves the bowl at 00:42 but answers \emph{a silver metal box}. VideoScale misses both reference times (00:42.29 and 01:55.12) yet answers correctly from two views of the tray.
\newpage
In Figure~\ref{fig:painting}, W19 ranks second because the early brushstrokes strongly favor \emph{a beach scene}. The later intervals and the last overview frame show the completed painting. Seeing them together lets the reader identify the subject despite the misleading early view.

\newpage
\subsection{A gap in temporal coverage}
In Figure~\ref{fig:missed-action}, the black hat identifies which appearance of the speaker the question refers to. W150 falls between the sampled intervals W145 and W152, and the closest overview frame comes 16 seconds after W150 ends. The ranking thus has no opportunity to select the action.

\newpage
\subsection{Diagnostic replay}
Replacing W181 with W150 changes the answer from \emph{a painting} to \emph{a basketball}. This diagnostic uses annotated timestamps solely to examine the effect of missing temporal coverage. All benchmark results use the original preview pool.

\end{document}